\documentclass[pdflatex,sn-mathphys-num]{sn-jnl}

\usepackage{graphicx}
\usepackage{amsmath,amssymb}
\usepackage{booktabs}
\usepackage{xcolor}
\hypersetup{hidelinks}

\begin{document}

\title[How Missing Labels Change Focal-Loss Comparisons in Pedestrian Attribute Recognition]{How Missing Labels Change Focal-Loss Comparisons in Pedestrian Attribute Recognition}

\author*[1]{\fnm{Houssam} \sur{El Mir}}\email{l202126100102@zjut.edu.cn}
\affil*[1]{\orgdiv{College of Computer Science and Technology},
  \orgname{Zhejiang University of Technology},
  \orgaddress{\city{Hangzhou}, \postcode{310023}, \country{China}}
  (student affiliation at the time of the study)}

\abstract{\noindent\textbf{Purpose.} To determine whether treating unannotated attributes as negatives changes the comparison between binary cross-entropy and focal loss in pedestrian attribute recognition.

\noindent\textbf{Methods.} We combined PETA and PA-100K into a dataset with 20 target attributes. PA-100K had no mapped annotation for 14 of them. We rescored 12 ResNet-18 checkpoints, trained and selected with unannotated entries encoded as negatives, without changing the models or checkpoint selection. We compared scoring policies at a fixed threshold of 0.5 and separately evaluated per-attribute thresholds fitted on validation labels eligible under each policy.

\noindent\textbf{Results.} At threshold 0.5, excluding unannotated entries increased mean macro-F1 by 1.31--4.00 percentage points across the four loss settings and shifted the highest-scoring setting from focal loss with $\alpha=0.50$ to $\alpha=0.75$. With thresholds fitted on observed validation labels, $\alpha=0.50$ instead achieved the highest mean (62.42\% versus 61.68\% for binary cross-entropy). None of the attributes met the original 5\% rarity cutoff when prevalence was calculated using observed training labels.

\noindent\textbf{Conclusion.} Label coverage and decision thresholds can change the ranking of the same trained models. These results quantify the effect of the evaluation protocol, not the effect of excluding unannotated entries during training.}


\maketitle

\section{Introduction}

Pedestrian attribute recognition predicts multiple visual descriptors, such as garment type or accessory presence, from a pedestrian image. Combining datasets can increase the number of training examples, but source taxonomies do not always cover the same descriptors. An attribute absent from a source taxonomy is not evidence that the attribute is absent from the image. When unannotated entries are encoded as negatives, they contribute to training and also change the target against which the model is evaluated. For example, a positive prediction on an unannotated entry counts as a false positive under zero filling, although the attribute's presence or absence has not been established.

We study this distinction in a comparison of unweighted binary cross-entropy (BCE) and focal loss~\cite{lin2017focal} on images drawn from PETA~\cite{deng2014pedestrian} and PA-100K~\cite{liu2017hydraplus}. The analysis builds on earlier pedestrian attribute recognition work~\cite{elmir2026}. At threshold 0.5, we hold the models and predictions constant and change only which entries are scored. We then fit thresholds on valid validation entries and report that comparison separately. The objective is to test whether the loss ranking depends on the evaluation protocol, not to propose a new loss or identify a universally optimal value of $\alpha$.

\section{Related work}

\paragraph{Pedestrian attribute benchmarks.} Jia et al.~\cite{jia2021reliable} examined how overlap in pedestrian identities can affect evaluations and proposed identity-disjoint benchmark splits. Wu et al.~\cite{wu2022inter} studied relationships among attributes as a way to improve recognition. The present work addresses a different issue: when benchmarks are merged, label coverage can differ by source even when every model uses the same split. We keep the original split and backbone fixed to isolate how the scoring rule affects comparisons among the same checkpoints.

\paragraph{Multi-label learning with incomplete annotations.} Yu et al.~\cite{yu2014missing} formulated multi-label learning with a loss defined on observed entries. Durand et al.~\cite{durand2019partial} studied deep convolutional models under partial annotation, while Cole et al.~\cite{cole2021single} examined the more restrictive setting in which each image has only one known positive label. In our composite dataset, the missing entries follow the source-to-target mapping rather than a single-positive labeling protocol. Unlike those studies of how to learn from incomplete labels, we ask how excluding unknowns at evaluation changes the measured performance of already-trained models.

\paragraph{Class imbalance and decision thresholds.} Focal loss down-weights easy examples~\cite{lin2017focal}; asymmetric loss uses different treatment for positive and negative examples in multi-label classification~\cite{ridnik2021asymmetric}. Neither changing the training objective nor adjusting a decision threshold supplies missing annotations. Work on F-measure maximization shows that the decision rule matters~\cite{lipton2014threshold,waegeman2014bayes}. We therefore distinguish a fixed cutoff, which allows a comparison at the same nominal threshold, from per-attribute cutoffs selected only on the validation partition. Neither comparison is a test of probability calibration.

\section{Materials and methods}

\subsection{Composite dataset and label coverage}

The composite dataset contains 19,000 images from PETA and a 90,000-image subset of PA-100K. A source-stratified 70/15/15 split (split seed 42) gives 76,300 training images, 16,350 validation images and 16,350 test images. The test split comprises 2,850 PETA and 13,500 PA-100K images. The same index manifest is used across conditions; disjoint indices do not establish that pedestrian identities are disjoint.

The unified taxonomy contains 20 attributes (Table~\ref{tab:coverage}). Fourteen have no mapped annotation in PA-100K. For instance, the original loader maps the PA-100K labels \texttt{HandBag}, \texttt{ShoulderBag} and \texttt{Backpack} to \texttt{hasBag}, which is not one of the 20 retained targets; none populates \texttt{hasBackpack}. The original loader initializes PA-100K targets to zero and uses no validity mask. Consequently, the same fill values enter training loss, checkpoint selection, threshold fitting and test scoring. For each of the 14 affected attributes, 82.57\% of test entries are unannotated PA-100K entries encoded as negatives. This percentage is a share of all test entries for that attribute, not a share of its encoded negatives.

\begin{table}[htbp]
\centering
\caption{Target attributes grouped by annotation coverage. Valid test counts are per attribute. Entries without a mapped annotation are excluded only in the observed-label rescore.}
\label{tab:coverage}
\small
\begin{tabular}{@{}lp{0.49\textwidth}r@{}}
\toprule
Coverage & Target attributes & Valid test labels \\
\midrule
PETA only & \raggedright upperDark, upperBright, upperLight, lowerDark, lowerBlue, lowerLight, upperTshirt, upperJacket, upperPattern, lowerJeans, hasMuffler, hasBackpack, footwearDark, footwearWhite & 2,850 \\
Both sources & \raggedright upperShortSleeve, upperLongSleeve, lowerTrousers, lowerShorts, hasHat, hasSunglasses & 16,350 \\
\bottomrule
\end{tabular}
\end{table}

\subsection{Original training and checkpoint selection}

All models use an ImageNet-pretrained ResNet-18~\cite{he2016deep} with a 20-logit linear output head. Images are resized to $224\times224$ and normalized using the ImageNet statistics. Training augmentation includes random resized cropping, horizontal flipping, rotation up to $15^\circ$ and color jitter. Validation and test use deterministic preprocessing. Training uses Adam with learning rate $10^{-3}$, $\beta_1=0.9$ and $\beta_2=0.999$, with no weight decay or learning-rate schedule, batch size 32, and FP16 autocast with gradient scaling. The epoch cap is 15, with early stopping after five epochs without an improvement in validation macro-F1. Checkpoint selection uses threshold 0.5 and the original zero-filled validation labels.

The four loss settings are unweighted BCE and focal loss with $\alpha\in\{0.25,0.50,0.75\}$ and $\gamma=2$. Each is run with seeds 42, 43 and 44. For a target $y$ and sigmoid score $p$, define $(p_t,\alpha_t)=(p,\alpha)$ when $y=1$ and $(1-p,1-\alpha)$ otherwise. The focal objective for one label is
\begin{equation}
\ell_{\mathrm{focal}}=-\alpha_t(1-p_t)^\gamma\log p_t.
\end{equation}
The unweighted BCE objective for one label is $-\log p_t$. Both objectives are averaged over the full batch-by-attribute matrix, including the zero-filled entries.

\subsection{Fixed-checkpoint rescore}

We retain all 12 selected checkpoints and recompute predictions on the same partitions. The split manifest checksum was verified, and the archived metrics were reproduced using the original FP16 autocast and evaluation batch size of 32. For observed-label evaluation, eligibility is determined by source annotation coverage, independently of target value and model prediction. Annotated negatives remain eligible. Each attribute has observed positives in validation and test.

For each seed, macro-F1 is the unweighted mean of the 20 attribute F1 scores. Each score is computed as $2TP/(2TP+FP+FN)$, with counts restricted to the entries eligible under the scoring policy. True negatives do not enter F1. The pooled test denominator is positive for every attribute because all 20 have observed positives. We then average the per-seed macro-F1 values across the three seeds.

We compare two decision rules for each scoring policy. The fixed rule predicts positive at $p\geq0.5$. The tuned rule sweeps thresholds from 0.05 to 0.95 in increments of 0.01, choosing the smallest threshold that maximizes validation F1 for each attribute. Threshold fitting uses only the validation entries eligible under the corresponding policy. Thresholds are applied unchanged to test predictions and do not affect checkpoint selection. This is decision-threshold tuning, not probability calibration.

\subsection{Analysis tools}

The validation figure was generated with Matplotlib from the saved epoch logs. Claude and Cursor were used to assist with drafting local analysis scripts, auditing the evaluation, and preparing the manuscript.

\section{Results}

\subsection{Effect of excluding unannotated entries}

At threshold 0.5, excluding unannotated entries increases mean macro-F1 for all four settings by 1.31--4.00 percentage points (Table~\ref{tab:main}). For these checkpoints and fixed predictions, the excluded entries all have an encoded target of zero. Removing them does not change $TP$ or $FN$ but can reduce $FP$. The size of the change differs across settings: focal loss with $\alpha=0.50$ has the highest mean under zero-filled scoring, whereas $\alpha=0.75$ has the highest mean on observed entries. At the fixed threshold, $\alpha=0.25$ remains below BCE under both scoring policies.

\begin{table}[htbp]
\centering
\caption{Test macro-F1 (\%) for the same 12 checkpoints, averaged across three seeds per setting. Tuned thresholds are fitted on validation entries eligible under the corresponding policy. All checkpoints were trained and selected with zero-filled labels. Bold marks the highest mean in each column and does not indicate statistical significance.}
\label{tab:main}
\small
\begin{tabular}{@{}lrrrr@{}}
\toprule
& \multicolumn{2}{c}{Zero-filled labels} & \multicolumn{2}{c}{Observed labels} \\
\cmidrule(lr){2-3}\cmidrule(l){4-5}
Loss & Fixed 0.5 & Tuned & Fixed 0.5 & Tuned \\
\midrule
BCE                  & 52.46 & 57.10 & 55.21 & 61.68 \\
Focal ($\alpha=0.25$) & 44.85 & 57.38 & 46.16 & 61.89 \\
Focal ($\alpha=0.50$) & \textbf{54.09} & \textbf{58.99} & 56.54 & \textbf{62.42} \\
Focal ($\alpha=0.75$) & 53.75 & 57.27 & \textbf{57.75} & 60.66 \\
\bottomrule
\end{tabular}
\end{table}

\subsection{Effect of fitting decision thresholds}

On observed entries, tuning thresholds on validation data changes the ordering again: the mean for $\alpha=0.50$ is highest (62.42\%), 0.74 percentage points above BCE (61.68\%). The setting with the highest fixed-threshold score, $\alpha=0.75$, has the lowest tuned mean (60.66\%). These are descriptive differences on one split. Unlike the fixed-threshold comparison, the tuned comparison across label policies changes both which entries are scored and which validation entries are used to fit the thresholds.

\subsection{Prevalence tiers and validation histories}

In the original analysis, nine attributes had an encoded test positive rate of at most 5\%. To isolate the effect of the denominator on tier assignment, we recomputed prevalence on the training split under both label policies. Using all 76,300 training images per attribute puts nine attributes at or below 5\%, all PETA-only. Using the 13,300 PETA training images as the denominator for PETA-only attributes and all 76,300 images for dual-source attributes leaves none in that tier. The original tier comparison cannot separate rarity from source coverage.

\begin{figure}[htbp]
\centering
\includegraphics[width=\linewidth]{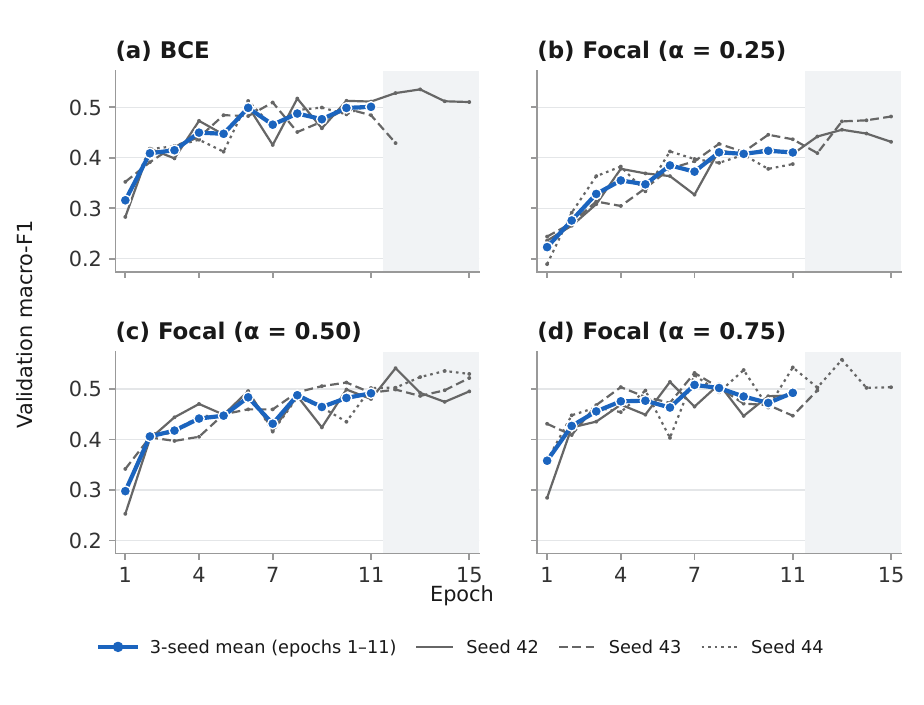}
\caption{Attribute-wise validation macro-F1 under the original zero-filled evaluation for (a) BCE and focal loss with (b) $\alpha=0.25$, (c) $\alpha=0.50$, and (d) $\alpha=0.75$. The solid, dashed, and dotted gray lines show the full histories of seeds 42, 43, and 44, respectively. Blue lines with circle markers show three-seed means over epochs 1--11. The gray-shaded interval shows individual histories only}
\label{fig:validation}
\end{figure}

Figure~\ref{fig:validation} documents the histories under the original zero-filled protocol. Individual curves include all 162 logged epoch scores; means are drawn only through epoch 11, the common window for all runs. Some seeds in every setting reached epoch 15, and all three did so at $\alpha=0.50$. These histories are not evidence that a loss converges faster or slower when evaluated on observed labels.

\section{Discussion and limitations}

The highest-scoring loss setting changes even when the checkpoints do not. Zero-filled labels can penalize a model for predicting an attribute that the source dataset never annotated. When this penalty varies across loss settings, identical preprocessing and evaluation code do not make the resulting ranking valid for observed labels. Likewise, a common threshold is useful for comparing fixed operating points, but the ranking need not persist when thresholds are fitted to each model. Reporting the annotation coverage, evaluation denominators and decision rule makes these comparisons interpretable.

The analysis cannot undo training or checkpoint selection on zero-filled labels. It therefore does not establish how training with a validity mask would affect scores or which loss would win under that protocol. The rescore is retrospective, on a previously examined split; it is not independent confirmation. The experiments use one backbone, one focal focusing parameter, and three training seeds per setting. Observed-label metrics also do not reveal performance on the unannotated entries themselves. For PETA-only attributes the observed-label result describes the PETA portion of the composite test set, not both sources.

\section{Conclusion}

In this PETA and PA-100K comparison, dropping unannotated entries changed the focal-loss ranking at threshold 0.5, and thresholds fitted on observed validation labels changed it again. The original reported rare tier also disappeared under an observed-training prevalence definition. The practical implication is to report annotation coverage and decision rules explicitly before attributing differences in macro-F1 to a loss function.

\backmatter

\section*{Statements and Declarations}
\noindent\textbf{Funding.} This research received no funding.

\noindent\textbf{Competing interests.} The author declares no competing interests.

\noindent\textbf{Data availability.} The study used publicly available benchmark datasets obtained from the \href{http://mmlab.ie.cuhk.edu.hk/projects/PETA.html}{PETA project} and the \href{https://github.com/xh-liu/HydraPlus-Net}{PA-100K project}, subject to their respective terms. The composite dataset is not redistributed with this article.

\noindent\textbf{Author contributions.} Houssam El Mir conducted the study independently and is the sole author of the manuscript.

\noindent\textbf{Code availability.} Evaluation code is available from the corresponding author upon reasonable request.

\noindent\textbf{Ethics and consent.} The study involved secondary analysis of existing pedestrian image datasets. No new participants were recruited and no new images were collected. The manuscript does not reproduce any participant images.

\end{document}